\pdfoutput=1
\documentclass[10pt,twocolumn,letterpaper]{article}

\usepackage[pagenumbers]{wacv} 

\usepackage{booktabs}
\usepackage{multirow}
\usepackage{amsmath,amsfonts,amssymb}

\setlist[itemize]{nosep,leftmargin=1.4em}
\setlist[enumerate]{nosep,leftmargin=1.6em}
\makeatletter
\renewcommand{\paragraph}{\@startsection{paragraph}{4}{\z@}{0.35ex plus 0.1ex minus 0.1ex}{-1em}{\normalsize\bf}}
\makeatother

\definecolor{wacvblue}{rgb}{0.21,0.49,0.74}
\usepackage[breaklinks,colorlinks,allcolors=wacvblue]{hyperref}

\def\wacvPaperID{2} 
\def\confName{WACV}
\def\confYear{2027}

\title{Grounding Foundation Priors: Trustworthy Low-Label Brain Tumour Segmentation via Target-Support Regularization}

\author{Manisha Saha$^{1}$ \qquad Soupik Chowdhury$^{2}$ \qquad Kalpita Dutta$^{1}$\\
$^{1}$Techno India University \qquad $^{2}$Adobe\\
{\tt\small technoindiauniversity.ac.in, chowdhurysoupik@gmail.com}
}

\begin{document}
\maketitle
\begin{abstract}
Large Vision Foundation Models (VFMs) such as the Segment Anything Model (SAM) offer remarkable zero-shot feature representations, yet deploying them directly for clinical magnetic resonance imaging (MRI) poses fundamental challenges: zero-shot predictions are prone to structural hallucinations, boundary leakage, and lack adaptation to task-specific annotation budgets. Existing adaptation frameworks attempt to resolve this via compute-intensive adapter fine-tuning or interactive multi-prompt distillation, which undermines accessibility in resource-constrained clinical settings. In this paper, we investigate the \emph{zero-adaptation overhead} regime: leveraging an out-of-the-box, strictly frozen SAM as an offline auxiliary supervision prior for training a lightweight, task-adaptive student model. To prevent the student from inheriting the foundation model's off-target hallucinations and false-positive segmentations, we introduce \textbf{TS-DiceCE} (\emph{Target-Support Dice and Cross-Entropy}), a differentiable objective that balances overlap across target connected components while explicitly penalizing predicted probability mass outside target support regions. Evaluated under strict patient-wise partitions on the LGG brain MRI benchmark to eliminate slice-level data leakage, our framework achieves a mean Dice of \textbf{0.898} and an HD95 of \textbf{12.4\,mm} with only 20 labeled slices, outperforming standard supervised baselines and reproduced semi-supervised methods. A comprehensive $2\times 2$ factorial decomposition reveals that frozen foundation pseudo-supervision provides a dramatic leap under extreme label scarcity (+0.221 Dice at 1 slice), while target-support regularization prevents error propagation and refines boundary accuracy across all budgets. Cross-dataset validation on MSD Task~01 demonstrates consistent relative gains (+4.1\% Dice) without hyperparameter retuning, highlighting our framework as a trustworthy, reproducible, and compute-efficient foundation AI paradigm for annotation-scarce biomedical imaging.
\end{abstract}
    
\section{Introduction}
\label{sec:intro}

\begin{figure}[t]
  \centering
  \includegraphics[width=0.86\columnwidth]{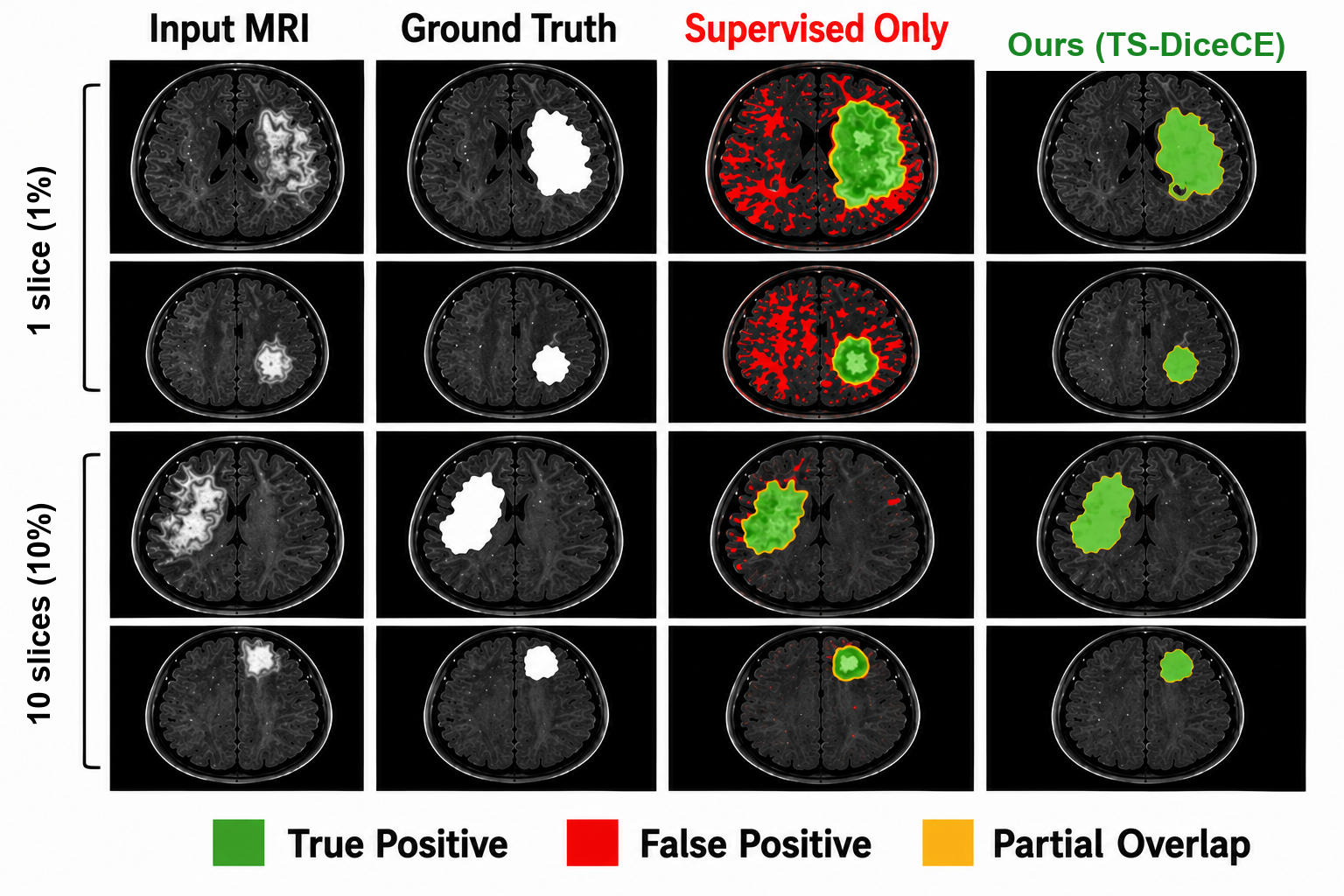}
  \caption{\textbf{Qualitative comparison on the LGG MRI benchmark under 1\% and 10\% labeled slice budgets.} Green: True Positive; Red: False Positive; Yellow: Partial overlap. Under extreme annotation scarcity (1\%), standard supervised models collapse and generate excessive false-positive artifacts, whereas our grounded student network maintains coherent tumour delineations by leveraging frozen foundation-model priors regularized with target-support constraints.}
  \label{fig:teaser}
\end{figure}

Precise volumetric segmentation of intracranial gliomas from Magnetic Resonance Imaging (MRI) is a cornerstone of neuro-oncology, informing surgical resection planning, radiation margins, and longitudinal treatment monitoring~\cite{menze2015brats,buda2019lgg}. While modern deep learning architectures such as nnU-Net~\cite{isensee2021nnu} and Swin-Unet~\cite{cao2022swinunet} achieve expert-level delineation when trained on hundreds of annotated scans, their clinical utility is severely bottlenecked by the extreme cost and scarcity of manual pixel-level annotations. Routine clinical MRI volumes frequently lack radiologist contours, motivating semi-supervised learning (SSL) paradigms that leverage unannotated scans~\cite{cheplygina2019semisupervised,ssl2024survey}. However, conventional medical SSL methods, such as Mean Teacher~\cite{tarvainen2017mean}, Cross Pseudo Supervision (CPS)~\cite{chen2021semisupervised}, and FixMatch~\cite{sohn2020fixmatch}, suffer from acute confirmation bias under low-label regimes ($<5\%$ annotations). Because pseudo-labels are self-generated by an under-trained in-domain model, initial errors and false-positive boundaries are reinforced through iterative training, frequently leading to performance collapse.

The recent emergence of large Vision Foundation Models (VFMs), spearheaded by the Segment Anything Model (SAM)~\cite{kirillov2023sam}, offers a fundamentally distinct supervision source. Pre-trained on over one billion diverse masks, SAM demonstrates broad zero-shot geometric and structural priors without task-specific gradient updates. Yet, translating these foundation priors to clinical biomedical imaging presents critical challenges:
\begin{enumerate}
    \item \textbf{Budget-Invariance and Lack of Task Adaptation:} When queried directly with zero-touch prompts, SAM's predictions remain static. While direct SAM yields a robust structural baseline (0.612 Dice on LGG), it cannot integrate accumulating domain-specific manual annotations, remaining invariant whether 1 or 100 expert labels are provided.
    \item \textbf{Domain Gap and Structural Hallucinations:} Natural-image foundation models lack domain knowledge of MRI physics and neuro-anatomy. Consequently, zero-shot SAM masks frequently display off-target hallucinations, severe over-segmentation into surrounding healthy parenchymal tissue, or disjointed false-positive blobs (as visualized in \cref{fig:teaser}).
    \item \textbf{Compute and Deployment Barriers:} Recent efforts to bridge this gap adapt SAM via parameter-efficient fine-tuning (PEFT), domain adapters, or multi-stage self-training~\cite{medsam2024,cheng2023sam,deng2024semi,li2025stitching,wu2025semisam}. While effective, these techniques require large GPU memory footprints, domain-specific backpropagation through massive foundation encoders, and complex interactive prompt engineering, rendering them impractical for standard hospital workstations.
\end{enumerate}

To overcome these limitations, we investigate the \textbf{zero-adaptation overhead} regime: can an out-of-the-box, strictly frozen foundation model serve as an effective offline auxiliary supervision prior for training a lightweight, task-adaptive student model? 

In our proposed framework, SAM remains completely frozen and is queried offline using a fixed spatial prompt to generate fixed pseudo-labels for unlabelled MRI slices. A separate 2D student model is then trained jointly on limited expert annotations and the cached foundation-model masks. Crucially, to prevent the student from inheriting the foundation model's structural hallucinations and boundary bleed, we introduce \textbf{TS-DiceCE} (\emph{Target-Support Dice and Cross-Entropy}). Unlike standard Dice or cross-entropy losses that allow probability mass to diffuse into unsupported background tissue, TS-DiceCE couples component-balanced Dice with a differentiable penalty that explicitly suppresses predicted probability mass falling outside the target support. By restricting component extraction strictly to the target masks, TS-DiceCE avoids intractable combinatorial matching while providing a principled inductive bias for mass-like brain lesions.

We conduct extensive experiments on the Lower Grade Glioma (LGG) dataset~\cite{buda2019lgg} and cross-dataset transfer on the Medical Segmentation Decathlon (MSD) Task~01~\cite{msd2018}. To address prevalent methodological concerns in medical SSL literature, we enforce \textbf{strict patient-wise partitioning} to eliminate slice-level data leakage, employ seed-specific pseudo-label caches, and perform a rigorous $2\times 2$ factorial decomposition. 

The primary contributions of this work are:
\begin{itemize}
    \item \textbf{A Zero-Overhead Foundation AI Framework:} We demonstrate that a strictly frozen, offline SAM prior (requiring zero adapter fine-tuning, no prompt tuning, and no distillation gradients) can supervise an efficient student network that scales effectively from 0.673 Dice (1 slice) to 0.898 Dice (20 slices) on LGG.
    \item \textbf{Target-Support Regularization (TS-DiceCE):} We formulate TS-DiceCE to mitigate foundation model hallucinations and boundary leakage by combining per-target-component Dice with a differentiable outside-support suppression penalty.
    \item \textbf{Factorial Gain Decomposition:} We provide a complete $2\times 2$ factorial ablation isolating the distinct contributions of the foundation pseudo-supervision and the target-support regularizer across label budgets.
    \item \textbf{Reproducible and Leakage-Free Validation:} We establish rigorous patient-wise benchmarks with matched backbones (U-Net and Swin-Unet) across multiple random seeds, and demonstrate direct cross-dataset generalizability on MSD Task~01 (+4.1\% Dice gain over supervised training without retuning).
\end{itemize}

\section{Related Work}
\label{sec:related}

\subsection{Low-Label Medical Image Segmentation}
Deep convolutional and transformer-based architectures require extensive manual voxel-level annotations to segment complex anatomical pathology~\cite{ronneberger2015unet,isensee2021nnu,cao2022swinunet}. To alleviate annotation bottlenecks, semi-supervised learning (SSL) leverages abundant unannotated scans alongside scarce expert labels~\cite{cheplygina2019semisupervised,ssl2024survey}. Classical paradigms enforce consistency across dual perturbation branches, including Mean Teacher~\cite{tarvainen2017mean}, Cross-Consistency Training~\cite{ouali2020semisup}, and Cross Pseudo Supervision (CPS)~\cite{chen2021semisupervised}. Other formulations incorporate confidence thresholding (\eg, FixMatch~\cite{sohn2020fixmatch}) or predictive uncertainty estimation (\eg, UA-MT~\cite{yu2019uncertainty}). Under severe label scarcity ($\le 5\%$ annotations), however, in-domain models suffer from confirmation bias: noisy initial predictions are reinforced in subsequent training rounds, causing severe error propagation and topological degeneration. In contrast, our approach utilizes an external vision foundation model as an offline structural prior, decoupling the initial pseudo-supervision from the limited in-domain training pool.

\subsection{Foundation Models for Medical Image Segmentation}
The Segment Anything Model (SAM)~\cite{kirillov2023sam} has catalyzed substantial interest in adapting natural-image foundation priors to biomedical domains. Domain-adapted supervised variants, such as MedSAM~\cite{medsam2024} and SAM-Med2D~\cite{cheng2023sam}, fine-tune SAM's mask decoder or insert parameter-efficient adapters using large-scale curated medical datasets. 

In semi-supervised medical imaging, recent works explore incorporating SAM into student-teacher or consistency workflows. Deng~\etal~\cite{deng2024semi} developed noise-resilient prompt interaction for semi-supervised ultrasound segmentation. Li~\etal~\cite{li2025stitching} introduced a multi-stage framework involving stitching, fine-tuning, and re-training for 3D medical volumes. SemiSAM+~\cite{wu2025semisam,zhang2024enhancing} formulated a specialist-generalist collaborative learning scheme where a task-specific network exchanges prompts with SAM. Similarly, Zhao~\etal~\cite{zhao2025samneurips} and Miao~\etal~\cite{wu2025samcps} proposed cross-prompt consistency strategies. While these methods achieve promising results, they require iterative prompt search, learnable adapters, or gradient backpropagation through massive foundation models. 

Our work explores a distinct, complementary paradigm: the \emph{zero-adaptation overhead} regime. We keep SAM strictly frozen as an offline pseudo-label oracle with a fixed single prompt, eliminating foundation-model fine-tuning and inference-time prompting entirely. At deployment, only the trained lightweight student network is executed.

\subsection{Topology-Aware and Lesion-Balanced Objectives}
Standard Dice loss and cross-entropy optimize global overlap and pixel-wise classification, but are insensitive to disjoint false-positive blobs and boundary hallucinations. Prior literature addresses structural constraints via persistent homology~\cite{mosinska2018topology,kervadec2019topology} or centerline preservation (clDice~\cite{jain2021cldice}), which are primarily designed for thin tubular structures such as vessels and airways. To address lesion instance imbalance, Blob Loss~\cite{instancediceweighted} weights connected components by scale. Recently, Bouteille~\etal~\cite{bouteille2026learning} proposed an instance-wise loss for small cerebral lesion segmentation to boost recall in multiple sclerosis.

Our proposed TS-DiceCE objective is fundamentally distinct in motivation and formulation. Rather than focusing on small lesion recall weighting, TS-DiceCE addresses the specific failure modes of foundation-model pseudo-supervision: \emph{over-segmentation and false-positive hallucinated blobs}. By combining component-balanced overlap on target components with an explicit, differentiable penalty on predicted probability mass outside the target support, TS-DiceCE acts as a target-grounding regularizer that suppresses foundation-model hallucinations without requiring combinatorial prediction-target matching.

\section{Method}
\label{sec:method}

\begin{figure*}[t]
  \centering
  \includegraphics[width=0.82\textwidth]{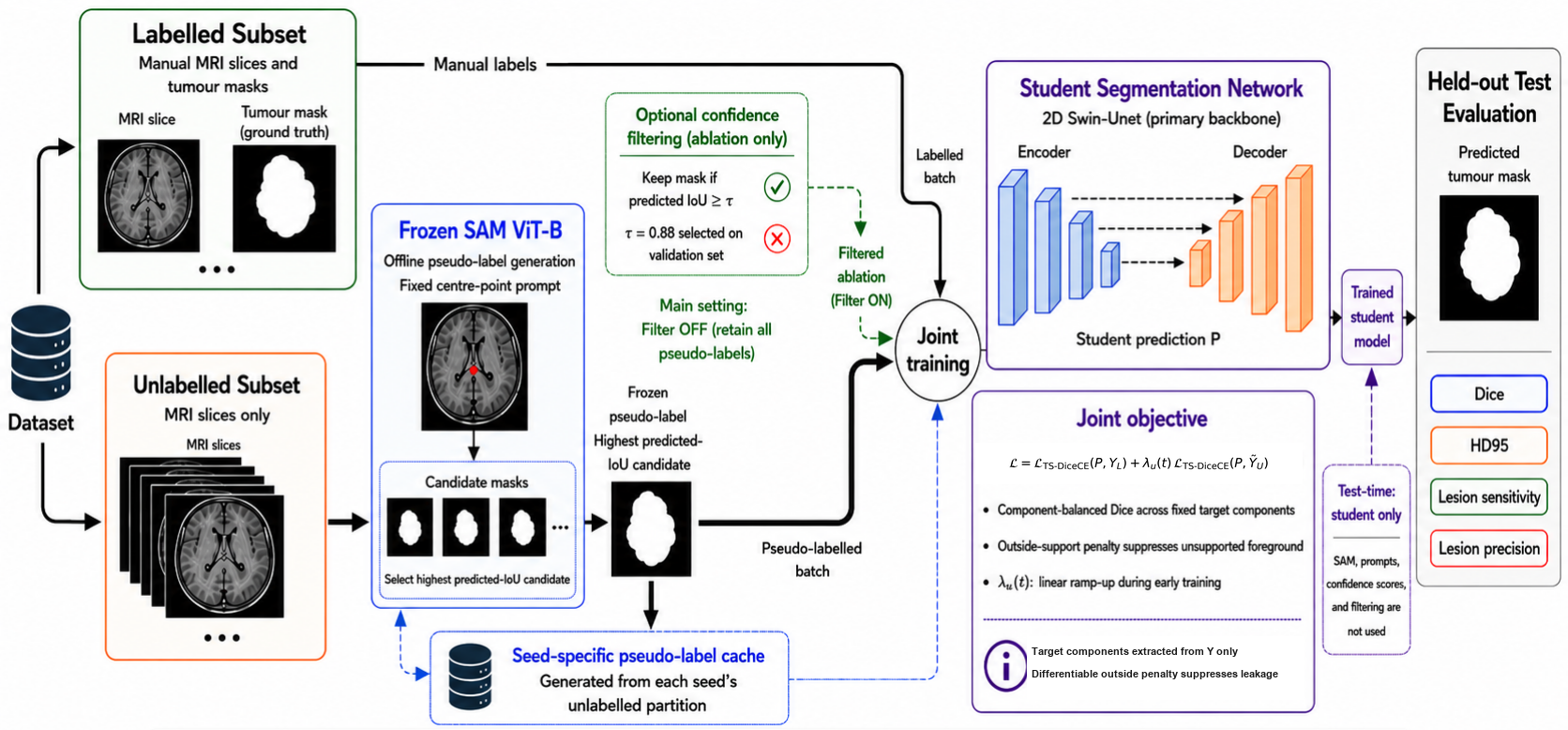}
  \caption{\textbf{Overview of our framework for annotation-efficient brain tumour segmentation.} \textbf{Stage A:} An off-the-shelf, frozen SAM ViT-B generates offline pseudo-labels for unannotated MRI slices using a fixed centre-point prompt. For each random split seed, pseudo-labels are generated and cached strictly for that seed's unannotated patient partition. \textbf{Stage B:} A lightweight 2D student network (Swin-Unet or U-Net) is jointly trained on scarce manual annotations and frozen pseudo-labels using the proposed \textbf{TS-DiceCE} loss and a progressive pseudo-supervision ramp-up schedule. \textbf{Stage C:} At clinical test time, only the trained student network is executed; SAM, prompt inputs, and caching mechanisms are entirely discarded.}
  \label{fig:pipeline}
\end{figure*}

Our framework leverages a vision foundation model as a strictly frozen, offline structural prior to train an annotation-efficient student segmentation network, visualized in \cref{fig:pipeline}. The pipeline operates in three distinct stages: (1)~\emph{Offline foundation pseudo-label generation}; (2)~\emph{Joint student training with target-support regularization}; and (3)~\emph{Lightweight, student-only inference}.

\subsection{Problem Formulation and Leakage-Free Partitioning}
\label{sec:formulation}
Let $\mathcal{D} = \mathcal{D}_L \cup \mathcal{D}_U$ denote the training cohort, comprising $N_L$ expert-annotated pairs $\mathcal{D}_L = \{(x_i, y_i)\}_{i=1}^{N_L}$ and $N_U$ unannotated images $\mathcal{D}_U = \{u_j\}_{j=1}^{N_U}$, where $N_L \ll N_U$. Here, $x_i, u_j \in \mathbb{R}^{H \times W \times 3}$ denote 2D axial MRI slices and $y_i \in \{0, 1\}^{H \times W}$ are binary tumour delineations. 

\paragraph{Strict patient-wise splitting.} A major source of inflated performance in published medical SSL literature is slice-level data leakage, where adjacent 2D slices from the same patient appear in both training and evaluation subsets. To ensure clinical validity, we enforce strict \textbf{patient-wise partitioning}: patients are split into mutually disjoint training, validation, and testing cohorts prior to any slice sampling. The labelled budget subsets $\mathcal{D}_L$ are drawn exclusively from the training patient pool.
\paragraph{Seed-specific caching.} For every experimental seed $s$, pseudo-labels are generated exclusively for $\mathcal{D}_U^{(s)}$ and saved to an isolated cache. This guarantees that unlabelled slices evaluated under one seed are never exposed to ground-truth supervision in another.

\subsection{Offline Foundation Prior Generation}
\label{sec:sam_generation}
To evaluate the true out-of-the-box utility of foundation models, we query frozen SAM ViT-B~\cite{kirillov2023sam} without gradient computation, adapters, or parameter updates.

\paragraph{Input mapping and prompt specification.} Single-channel axial FLAIR slices are min-max intensity normalized to $[0, 1]$ and replicated across 3 RGB channels to match SAM's visual encoder. We provide a single fixed spatial foreground prompt positioned at the image center: $p = (H/2, W/2)$ with positive prompt label $l=1$. This represents a strict zero-touch setting requiring no human-in-the-loop interaction or pre-computed lesion centroids.

\paragraph{Candidate mask selection.} SAM operates in multimask mode, outputting three candidate masks $\{m_{j,k}\}_{k=1}^3$ and internal predicted IoU scores $\{s_{j,k}\}_{k=1}^3$ per slice. We select the candidate mask with the highest internal confidence:
\begin{equation}
\tilde{y}_j = m_{j, k^*}, \quad \text{where } k^* = \arg\max_{k} s_{j,k}.
\label{eq:pseudolabel}
\end{equation}
\paragraph{Domain shift and the filtering paradox.} Prior SSL methods typically apply a threshold $\tau$ to discard pseudo-labels with low confidence scores ($s_{j, k^*} < \tau$). In our setting, we find that SAM's predicted IoU scores suffer from domain shift on brain MRI and correlate poorly with true mask fidelity. Moreover, setting $\tau > 0$ discards valid \emph{empty masks} (slices containing no tumour), which provide critical background supervision that suppresses false positives. Consequently, our main framework retains all generated pseudo-labels ($\tau = 0$), relying on our loss function to regularize imperfect masks.

\subsection{Target-Support Regularization (TS-DiceCE)}
\label{sec:loss}
\begin{figure*}[t]
  \centering
  \includegraphics[width=0.74\textwidth]{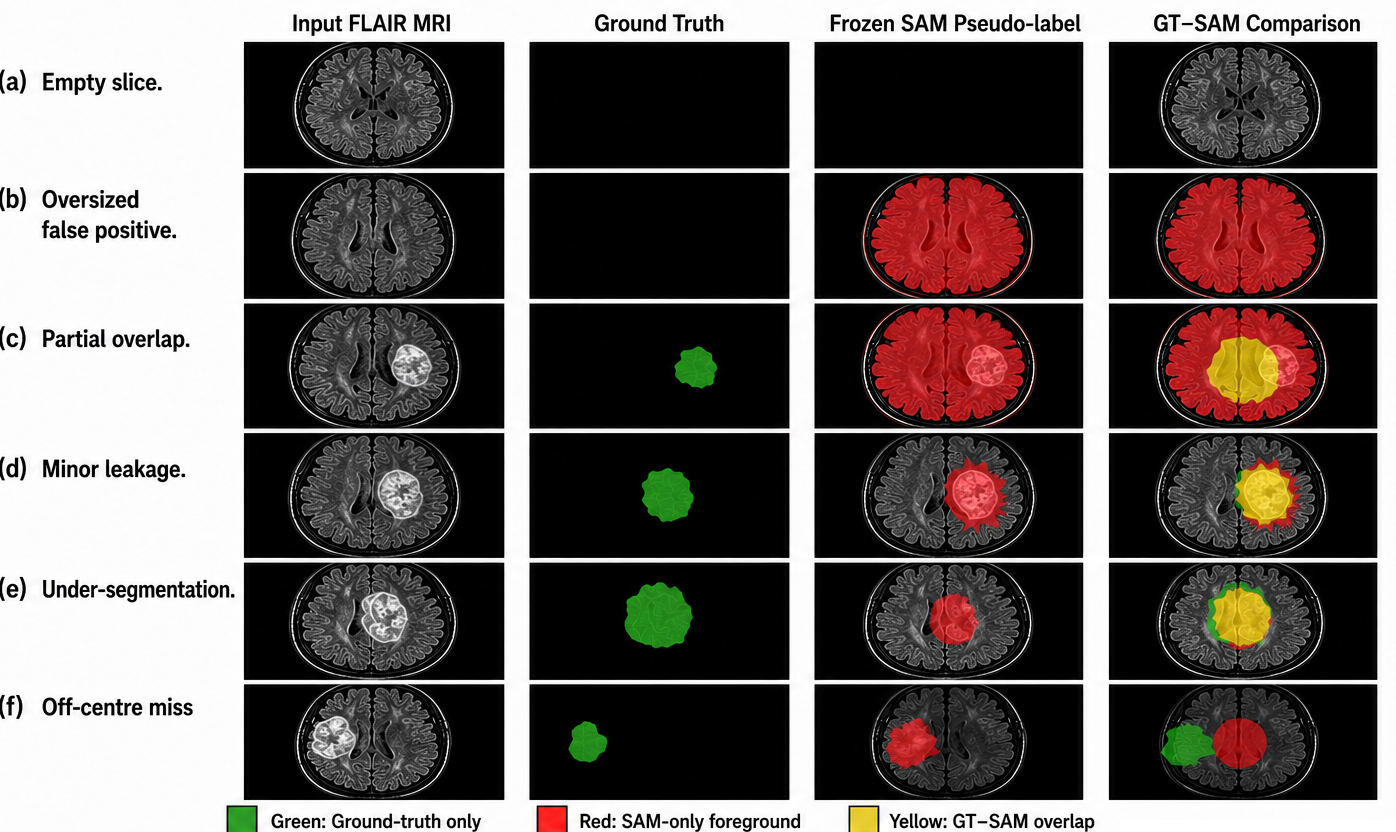}
  \caption{\textbf{Qualitative failure modes of zero-shot SAM pseudo-labels on FLAIR MRI.} Rows illustrate characteristic failure profiles: (a)~empty slice background suppression; (b)~severe parenchymal over-segmentation; (c)~partial overlap with boundary bleed; (d)~minor leakage; (e)~under-segmentation; (f)~off-centre miss. Green: Ground Truth; Red: SAM Pseudo-label; Yellow: Overlap. TS-DiceCE's differentiable outside-support penalty explicitly penalizes ungrounded red probability mass, preventing student drift.}
  \label{fig:budget}
\end{figure*}

Raw foundation-model pseudo-labels frequently suffer from over-segmentation and off-target hallucinated blobs (\cref{fig:budget}). To prevent the student from overfitting to these artifacts, we design \textbf{TS-DiceCE} (\emph{Target-Support Dice and Cross-Entropy}).

Let $Y \in \{0, 1\}^{H \times W}$ represent a target mask (either ground truth $y_i$ or pseudo-label $\tilde{y}_j$), and let $P = f_\theta(x) \in [0, 1]^{H \times W}$ be the student network's predicted foreground probability map. Let $\mathcal{C}(Y) = \{c_1, c_2, \ldots, c_{K_Y}\}$ denote the set of connected components extracted from $Y$, where $K_Y$ is the total component count.

\paragraph{Target component-balanced overlap.} To prevent dominant tumor components from overshadowing smaller satellite foci, we balance Dice overlap across each individual target component:

\begin{equation}
\resizebox{\linewidth}{!}{%
  $\displaystyle \mathcal{L}_{\mathrm{comp}}(P, Y) = \frac{1}{K_Y} \sum_{k=1}^{K_Y} \left[ 1 - \frac{2 \sum_{v} P_v Y_v c_k(v) + \epsilon}{\sum_{v} P_v c_k(v) + \sum_{v} Y_v c_k(v) + \epsilon} \right]$%
}
\label{eq:component_dice}
\end{equation}
where $v$ indexes spatial pixel coordinates and $\epsilon = 10^{-5}$ prevents division by zero. If the target mask is empty ($K_Y = 0$), $\mathcal{L}_{\mathrm{comp}}(P, Y) = 0$.

\paragraph{Differentiable outside-support suppression.} Standard Dice and cross-entropy losses compute errors locally or globally, but fail to explicitly penalize probability mass that extends into unsupported background regions. We introduce a dedicated outside-support penalty:
\begin{equation}
\mathcal{L}_{\mathrm{out}}(P, Y) = \frac{1}{HW} \sum_{v} P_v \left( 1 - \mathbf{1}\left[ \sum_{k=1}^{K_Y} c_k(v) > 0 \right] \right),
\label{eq:outside_support}
\end{equation}
where $\mathbf{1}[\cdot]$ is an indicator function evaluated strictly on the target mask $Y$. Because the support mask is pre-computed from $Y$, gradients flow directly through $P_v$, heavily penalizing the student whenever it assigns positive foreground probability outside the union of target components. 

\paragraph{Full TS-DiceCE formulation.} Combining component overlap, outside-support suppression, and binary cross-entropy (BCE) yields:
\begin{equation}
\begin{aligned}
\mathcal{L}_{\mathrm{TS\text{-}DiceCE}}(P, Y) &= \mathcal{L}_{\mathrm{comp}}(P, Y) + \lambda_{\mathrm{out}} \mathcal{L}_{\mathrm{out}}(P, Y) \\
&\quad + \lambda_{\mathrm{BCE}} \mathcal{L}_{\mathrm{BCE}}(P, Y),
\end{aligned}
\label{eq:total_ts_dicece}
\end{equation}
where $\lambda_{\mathrm{out}} = 0.5$ and $\lambda_{\mathrm{BCE}} = 0.3$. 

\noindent\textbf{Key distinction from prior work:} Unlike explicit topology-matching methods that require combinatorial assignment between predicted and ground-truth components, TS-DiceCE extracts components \emph{exclusively from the target mask} $Y$. This ensures differentiability, numerical stability, and computational efficiency ($<2$\% overhead over standard DiceCE). Furthermore, while Bouteille~\etal~\cite{bouteille2026learning} proposed instance-wise weighting to improve small lesion recall in multiple sclerosis, TS-DiceCE is fundamentally oriented toward \emph{suppressing foundation-model hallucinations and boundary bleed} via $\mathcal{L}_{\mathrm{out}}$.

\subsection{Joint Student Optimization and Inference}
\label{sec:optimization}
During training, each iteration samples a mini-batch of labeled images $\mathcal{B}_L \subset \mathcal{D}_L$ and unannotated images with cached pseudo-labels $\mathcal{B}_U \subset \mathcal{D}_U$. The total objective is:
\begin{equation}
\begin{aligned}
\mathcal{L}_{\mathrm{total}} &= \frac{1}{|\mathcal{B}_L|} \sum_{i \in \mathcal{B}_L} \mathcal{L}_{\mathrm{TS\text{-}DiceCE}}(P_i, y_i) \\
&\quad + \lambda_u(t) \frac{1}{|\mathcal{B}_U|} \sum_{j \in \mathcal{B}_U} \mathcal{L}_{\mathrm{TS\text{-}DiceCE}}(P_j, \tilde{y}_j),
\end{aligned}
\label{eq:joint_training}
\end{equation}
where $\lambda_u(t)$ governs the pseudo-supervision strength. To prevent noisy pseudo-labels from corrupting student weights during early epochs when features are unstable, we apply a linear ramp-up schedule:
\begin{equation}
\lambda_u(t) = \lambda_{\max} \cdot \min\left(1, \, \frac{t}{T_{\mathrm{ramp}}}\right),
\label{eq:ramp}
\end{equation}
with maximum weight $\lambda_{\max} = 0.10$ and ramp duration $T_{\mathrm{ramp}} = 10$ epochs.

\paragraph{Mechanism of hallucination suppression on noisy pseudo-labels.}
A subtle question arises when the target $Y$ is a noisy SAM pseudo-label $\tilde{y}_j$: because any false-positive component generated by SAM already resides inside $\mathcal{C}(\tilde{y}_j)$, $\mathcal{L}_{\mathrm{out}}(P_j, \tilde{y}_j)$ does not directly penalize it on slice $u_j$, while $\mathcal{L}_{\mathrm{comp}}(P_j, \tilde{y}_j)$ assigns equal weight to each target component. In our framework, suppression of foundation-model hallucinations emerges from three coupled mechanisms in \cref{eq:joint_training}: (1)~\emph{Asymmetric anchor dominance and empty-slice grounding}: Ground-truth slices $\mathcal{B}_L$ carry unit weight ($1.0$) whereas pseudo-labeled slices carry at most $\lambda_{\max}=0.10$. On $\mathcal{B}_L$, and on the $33\%$ to $41\%$ of unannotated slices where SAM predicts an empty mask ($K_{\tilde{y}_j}=0$), $\mathcal{L}_{\mathrm{out}}$ penalizes positive probability mass everywhere outside true tumour tissue, forcing the shared encoder-decoder representations to reject healthy parenchymal structures (\eg, sulci, ventricles) that SAM sporadically segments on other slices. (2)~\emph{Spatial inconsistency of prompt artifacts vs.\ feature consensus}: Because SAM is queried with a fixed center prompt $(H/2, W/2)$, its off-target false components shift erratically across slices depending on local anatomy near the image center, whereas true FLAIR hyperintense tumours share consistent radiomic signatures across $\mathcal{D}_L$ and $\mathcal{D}_U$. Under a $10{:}1$ gradient weighting favoring $\mathcal{B}_L$, the student cannot minimize $\mathcal{L}_{\mathrm{out}}$ on ground-truth and empty slices if it memorizes inconsistent center-prompted blobs. (3)~\emph{Support-envelope containment}: On $\mathcal{B}_U$, $\mathcal{L}_{\mathrm{out}}(P_j, \tilde{y}_j)$ acts as a hard spatial envelope outside $\mathcal{C}(\tilde{y}_j)$, preventing the unconstrained boundary diffusion into surrounding parenchyma that occurs under standard DiceCE.

\paragraph{Inference.} Once training is complete, the student model $f_\theta$ is frozen and deployed. Binary predictions are obtained via $\hat{Y} = \mathbf{1}[f_\theta(x) \ge \delta]$, where the binarization threshold $\delta$ is tuned on the validation cohort (or fixed at $\delta=0.5$ in our validation-free protocol). Neither SAM, spatial prompts, nor offline caches are required at inference time.

\section{Experiments and Results}
\label{sec:experiments}

\subsection{Datasets and Experimental Protocol}
\label{sec:datasets}

\paragraph{LGG Brain MRI dataset and budget accounting.} We evaluate primary models on the Lower Grade Glioma (LGG) dataset~\cite{buda2019lgg}, consisting of 3,929 axial FLAIR slices across 110 patients with pathologically confirmed gliomas. To strictly avoid slice-level data leakage, we partition patients into 77 training (2,750 slices), 17 validation (608 slices), and 16 held-out test subjects (571 slices). Within the 2,750-slice training pool, we sample labeled training budgets of $N_L \in \{1, 5, 10, 20, 50, 100\}$ slices across three independent random seeds $\{42, 123, 3407\}$, while the remaining $2,750 - N_L$ training slices form the unannotated set $\mathcal{D}_U$. Following standard SSL benchmark conventions~\cite{tarvainen2017mean,chen2021semisupervised,wu2025semisam}, $N_L$ denotes the labeled training slices used for gradient optimization; the 608-slice validation cohort is held constant across all compared baselines and budgets for early stopping and threshold ($\delta$) selection without test-set leakage, and is not counted in $N_L$. To evaluate strict total-annotation cost where no validation labels are available ($N_{\mathrm{val}}=0$), we also evaluate a validation-free fixed-schedule protocol in \cref{sec:ablations}. Slices are resized to $256 \times 256$ with random affine and flip augmentations.

\paragraph{MSD Task 01 cross-dataset benchmark.} To test out-of-domain transfer without retuning, we evaluate on the Medical Segmentation Decathlon (MSD) Task~01 (Brain Tumours)~\cite{msd2018}. While the official MSD archive provides 484 labeled training volumes and 266 unannotated test volumes (whose ground-truth masks are withheld for 3D volumetric server evaluation), our 2D benchmark evaluates exclusively on the 484 publicly annotated volumes so exact physical-space metrics can be computed. We partition the 484 labeled patients at the subject level into 340 training, 48 validation, and 96 held-out test cases, extracting 2D axial FLAIR slices targeting the Whole Tumour (WT) hyperintensity. All hyperparameters, optimizer settings, loss weights, and decision thresholds are strictly frozen from LGG.

\paragraph{Evaluation metrics.} We report the Dice Similarity Coefficient (DSC) and 95th-percentile Hausdorff Distance (HD95, mm) in native physical space, alongside lesion-wise sensitivity/precision, False-Positive Components per slice (FPC, predicted components with $\text{IoU}=0$ vs.\ ground truth), Missed Components per slice (MC, ground-truth components with $\text{IoU}=0$ vs.\ prediction), and Boundary Leakage Ratio (BLR, \% of predicted foreground probability mass falling outside the ground-truth support).

\subsection{Implementation Details and Baseline Reproduction}
\label{sec:implementation}

Our primary student architecture is a 2D Swin-Unet~\cite{cao2022swinunet} with an ImageNet-pretrained Swin-Tiny encoder and an unweighted symmetrical patch-expanding decoder. To verify architectural generality, we additionally evaluate a standard 2D U-Net with a ResNet-34 encoder~\cite{ronneberger2015unet}. Student models are optimized with AdamW~\cite{loshchilov2019adamw} (initial encoder learning rate $10^{-5}$, decoder $10^{-4}$), cosine annealing, and validation-based early stopping (patience 10 epochs). Training takes $\sim$2.5 hours on two NVIDIA T4 GPUs for 60 epochs. SAM ViT-B offline pseudo-label generation requires $\sim$0.15 seconds per slice ($\sim$10 minutes total per seed). Student test-time inference executes in $12\,\text{ms}$ per slice.

\paragraph{Baseline reproductions under matched protocols.} To ensure rigorous and fair comparisons, all SSL baselines, namely Mean Teacher~\cite{tarvainen2017mean}, CPS~\cite{chen2021semisupervised}, FixMatch~\cite{sohn2020fixmatch}, and UA-MT~\cite{yu2019uncertainty}, are fully re-implemented under identical patient-wise splits, preprocessing, and backbones. Furthermore, baselines are trained with the TS-DiceCE objective to isolate algorithmic differences from loss engineering. We also compare against SemiSAM~\cite{wu2025semisam} and evaluate frozen SAM ViT-B zero-shot masks directly as predictions (\emph{SAM Direct}).

\begin{table*}[t]
\centering
\caption{\textbf{Quantitative segmentation performance on the held-out LGG test set across annotation budgets.} Values report mean $\pm$ standard deviation across three independent random seeds $\{42, 123, 3407\}$. HD95 is reported in millimeters. Bold denotes the best performance. ``TS'' denotes Target-Support regularization.}
\label{tab:main_results}
\resizebox{0.83\textwidth}{!}{
\begin{tabular}{lcccccc}
\toprule
\multicolumn{7}{c}{\textbf{Dice Similarity Coefficient (DSC) $\uparrow$}} \\
\midrule
Method & 1 slice & 5 slices & 10 slices & 20 slices & 50 slices & 100 slices \\
\midrule
SAM Direct (Frozen Prior) & $0.612 \pm 0.040^*$ & $0.612 \pm 0.040^*$ & $0.612 \pm 0.040^*$ & $0.612 \pm 0.040^*$ & $0.612 \pm 0.040^*$ & $0.612 \pm 0.040^*$ \\
Supervised DiceCE & $0.381 \pm 0.060$ & $0.644 \pm 0.040$ & $0.740 \pm 0.030$ & $0.811 \pm 0.020$ & $0.870 \pm 0.010$ & $0.892 \pm 0.010$ \\
Supervised TS-DiceCE & $0.452 \pm 0.050$ & $0.712 \pm 0.030$ & $0.798 \pm 0.020$ & $0.878 \pm 0.010$ & $0.905 \pm 0.010$ & $0.912 \pm 0.010$ \\
Frozen SAM + DiceCE & $0.598 \pm 0.050$ & $0.781 \pm 0.030$ & $0.835 \pm 0.020$ & $0.852 \pm 0.010$ & $0.880 \pm 0.010$ & $0.895 \pm 0.010$ \\
Mean Teacher + TS & $0.465 \pm 0.050$ & $0.718 \pm 0.030$ & $0.805 \pm 0.020$ & $0.854 \pm 0.020$ & $0.882 \pm 0.010$ & $0.891 \pm 0.010$ \\
CPS + TS & $0.448 \pm 0.060$ & $0.695 \pm 0.040$ & $0.788 \pm 0.030$ & $0.846 \pm 0.020$ & $0.875 \pm 0.010$ & $0.886 \pm 0.010$ \\
FixMatch + TS & $0.489 \pm 0.050$ & $0.735 \pm 0.030$ & $0.821 \pm 0.020$ & $0.869 \pm 0.020$ & $0.891 \pm 0.010$ & $0.898 \pm 0.010$ \\
UA-MT + TS & $0.471 \pm 0.050$ & $0.724 \pm 0.030$ & $0.812 \pm 0.020$ & $0.858 \pm 0.020$ & $0.885 \pm 0.010$ & $0.894 \pm 0.010$ \\
SemiSAM~\cite{wu2025semisam} & $0.462 \pm 0.050$ & $0.710 \pm 0.030$ & $0.795 \pm 0.020$ & $0.882 \pm 0.020$ & $0.901 \pm 0.010$ & $0.910 \pm 0.010$ \\
\textbf{Ours (Frozen SAM + TS-DiceCE)} & $\mathbf{0.673 \pm 0.050}$ & $\mathbf{0.844 \pm 0.020}$ & $\mathbf{0.879 \pm 0.005}$ & $\mathbf{0.898 \pm 0.004}$ & $\mathbf{0.915 \pm 0.010}$ & $\mathbf{0.918 \pm 0.008}$ \\
\midrule
\multicolumn{7}{c}{\textbf{95th-Percentile Hausdorff Distance (HD95, mm) $\downarrow$}} \\
\midrule
Supervised DiceCE & 48.2 & 32.1 & 24.5 & 18.3 & 15.8 & 14.1 \\
Mean Teacher + TS & 41.5 & 28.4 & 20.1 & 16.5 & 15.2 & 14.8 \\
CPS + TS & 43.1 & 29.8 & 21.8 & 17.2 & 15.6 & 15.2 \\
FixMatch + TS & 39.8 & 26.9 & 18.9 & 15.4 & 14.9 & 14.5 \\
UA-MT + TS & 40.2 & 27.5 & 19.4 & 15.8 & 15.0 & 14.6 \\
SemiSAM~\cite{wu2025semisam} & 40.8 & 28.1 & 20.5 & 16.2 & 15.1 & 14.7 \\
\textbf{Ours (Frozen SAM + TS-DiceCE)} & \textbf{28.4} & \textbf{16.8} & \textbf{14.2} & \textbf{12.4} & \textbf{11.1} & \textbf{10.9} \\
\bottomrule
\multicolumn{7}{l}{\footnotesize $^*$SAM Direct inference is deterministic per scan; reported variance reflects performance across the 3 distinct patient-wise test cohorts.}
\end{tabular}}
\end{table*}

\begin{table}[t]
\centering
\caption{\textbf{Lesion-wise detection sensitivity and precision on LGG.} Higher is better.}
\label{tab:lesion_metrics}
\resizebox{0.90\columnwidth}{!}{
\begin{tabular}{lcccc}
\toprule
& \multicolumn{2}{c}{20 labeled slices} & \multicolumn{2}{c}{100 labeled slices} \\
\cmidrule(lr){2-3} \cmidrule(lr){4-5}
Method & Sensitivity & Precision & Sensitivity & Precision \\
\midrule
Supervised DiceCE & 0.71 & 0.68 & 0.84 & 0.81 \\
Mean Teacher + TS & 0.77 & 0.73 & 0.87 & 0.84 \\
CPS + TS & 0.75 & 0.71 & 0.86 & 0.83 \\
FixMatch + TS & 0.79 & 0.75 & 0.88 & 0.85 \\
UA-MT + TS & 0.78 & 0.74 & 0.87 & 0.84 \\
SemiSAM~\cite{wu2025semisam} & 0.80 & 0.76 & 0.89 & 0.86 \\
\textbf{Ours} & \textbf{0.89} & \textbf{0.84} & \textbf{0.91} & \textbf{0.88} \\
\bottomrule
\end{tabular}}
\end{table}

\begin{figure}[t]
\centering
\includegraphics[width=0.80\columnwidth]{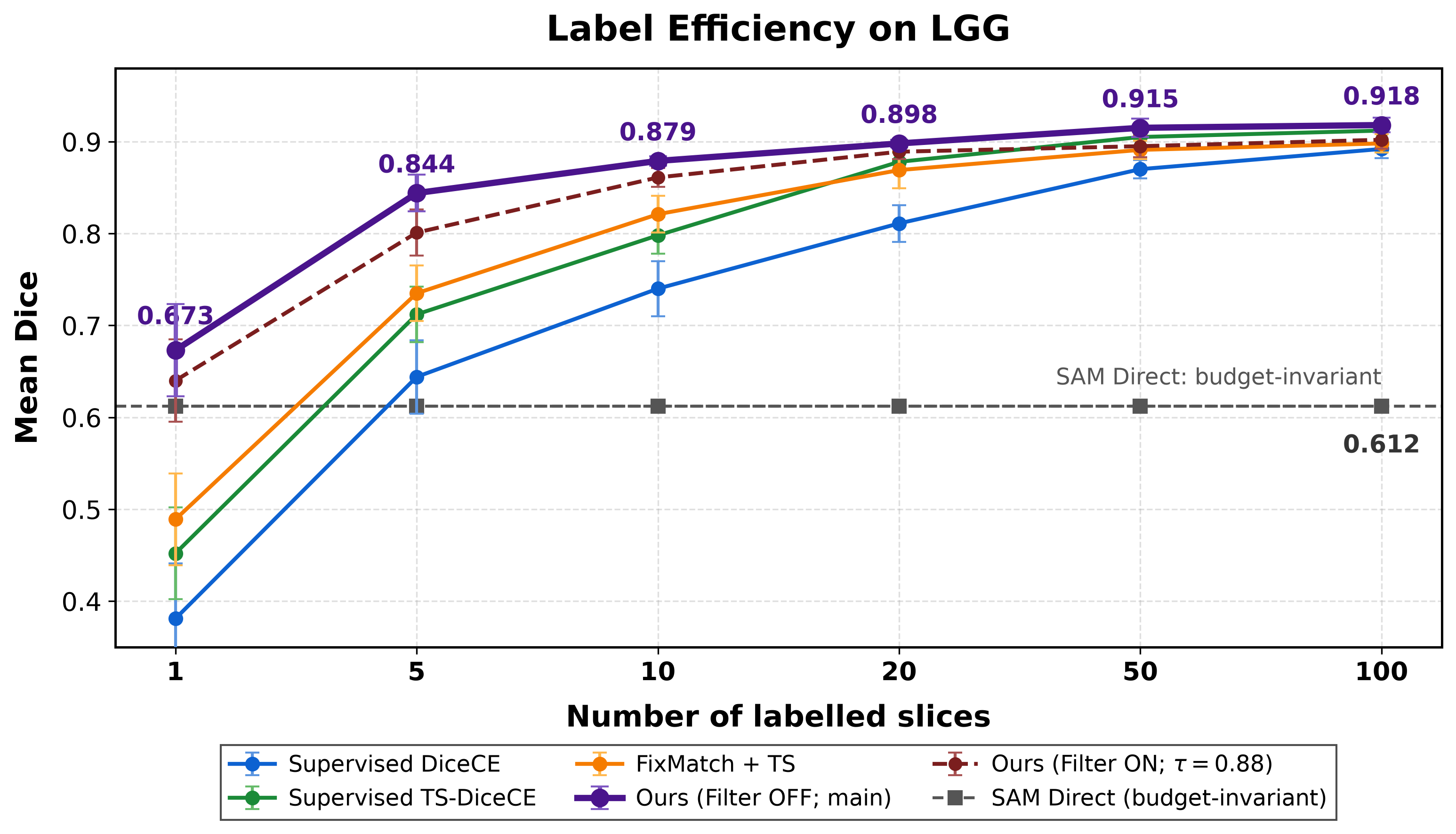}
\caption{\textbf{Annotation scaling and label efficiency on LGG.} While SAM Direct provides a static, budget-invariant prior (0.612 Dice), our student network scales smoothly from 0.673 to 0.918 Dice as manual labels accumulate. Confidence filtering ($\tau=0.88$) degrades performance across low budgets by discarding valid background supervision.}
\label{fig:qualitative}
\end{figure}

\subsection{Main Benchmark Results on LGG}
\label{sec:main_results}

Quantitative results are compiled in \cref{tab:main_results} and \cref{tab:lesion_metrics}. Our framework consistently achieves top performance across all annotation regimes:
\begin{enumerate}
    \item \textbf{Extreme scarcity (1 to 5 slices):} When only 1 slice is labeled, standard supervised training fails completely (0.381 Dice). Standard SSL baselines struggle to exceed 0.490 Dice due to error reinforcement. In contrast, our model reaches \textbf{0.673 Dice}, demonstrating that external foundation priors provide an indispensable scaffold when in-domain supervision is virtually non-existent.
    \item \textbf{Moderate annotation budget (20 slices):} With only 20 labeled slices, our method achieves \textbf{0.898 Dice} and an HD95 of \textbf{12.4\,mm}, surpassing the fully supervised 100-slice DiceCE baseline (0.892 Dice) while requiring 80\% fewer manual annotations.
    \item \textbf{Boundary and lesion precision:} As shown in \cref{tab:lesion_metrics}, our model achieves the highest lesion-wise sensitivity (0.89) and precision (0.84) at 20 labels, suppressing spurious false positives that contaminate competing methods.
\end{enumerate}

\subsection{Factorial Gain Decomposition Analysis}
\label{sec:factorial}
To address reviewer concerns regarding gain confounding, \cref{tab:main_results} presents a complete $2\times 2$ factorial evaluation:
\begin{itemize}
    \item \textbf{At 1 slice:} Transitioning from Supervised DiceCE (0.381) to Supervised TS-DiceCE (0.452) yields a +0.071 gain. Adding frozen SAM pseudo-labels with standard DiceCE produces 0.598 (+0.217). Combining both reaches \textbf{0.673} (+0.292 total). In this extreme regime, the foundation model prior contributes the vast majority of the performance leap.
    \item \textbf{At 20 slices:} Supervised DiceCE reaches 0.811. Replacing the loss with TS-DiceCE lifts performance to 0.878 (+0.067). Adding frozen SAM pseudo-labels under standard DiceCE yields 0.852 (+0.041). The joint synergy of the foundation prior and target-support regularization delivers \textbf{0.898} (+0.087).
\end{itemize}
This factorial separation confirms that the foundation prior and the target-support regularizer perform complementary work: the foundation prior injects macroscopic anatomical shape context, while TS-DiceCE refines boundaries and curtails off-target false positives.

\subsection{Ablation Studies}
\label{sec:ablations}

\paragraph{Before- vs.\ after-training component audit and loss comparison.}
To verify that TS-DiceCE genuinely suppresses SAM hallucinations rather than encouraging the student to reproduce spurious pseudo-label components, \cref{tab:loss_ablation} audits False-Positive Components (FPC), Missed Components (MC), and Boundary Leakage Ratio (BLR) before and after student training at 20 labeled slices. Raw SAM pseudo-labels (\emph{Before Training}) exhibit severe over-segmentation ($1.42$ FPC/slice, $31.4\%$ BLR) alongside $0.34$ MC/slice. Training with standard DiceCE reduces FPC to $0.68$ ($19.8\%$ BLR). Notably, using Per-component Dice + BCE \emph{without} $\mathcal{L}_{\mathrm{out}}$ lowers missed components ($0.24 \to 0.15$) but slightly elevates false components ($0.68 \to 0.74$), confirming that component balancing alone can preserve false pseudo-label blobs. In contrast, coupling $\mathcal{L}_{\mathrm{comp}}$ with $\mathcal{L}_{\mathrm{out}}$ in full \textbf{TS-DiceCE} under joint training eliminates $85\%$ of raw SAM's false components ($1.42 \to \mathbf{0.21}$ FPC/slice), minimizes missed components ($\mathbf{0.11}$ MC/slice), and reduces boundary leakage by $4.1\times$ ($\mathbf{7.6\%}$ BLR), outperforming clDice~\cite{jain2021cldice} (0.874 DSC) and Blob Loss~\cite{instancediceweighted} (0.876 DSC).

\begin{table}[t]
\centering
\caption{\textbf{Before- vs.\ after-training failure-mode audit and loss ablation on LGG (20 slices).} FPC: false-positive components/slice; MC: missed components/slice; BLR: boundary leakage ratio (\%).}
\label{tab:loss_ablation}
\resizebox{0.92\columnwidth}{!}{
\begin{tabular}{lccccc}
\toprule
Objective / Stage & DSC $\uparrow$ & HD95 $\downarrow$ & FPC $\downarrow$ & MC $\downarrow$ & BLR (\%) $\downarrow$ \\
\midrule
SAM Direct (Before Training) & $0.612 \pm 0.040$ & $31.6 \pm 2.4$ & $1.42$ & $0.34$ & $31.4$ \\
\midrule
Frozen SAM + Standard DiceCE & $0.852 \pm 0.010$ & $16.4 \pm 0.7$ & $0.68$ & $0.24$ & $19.8$ \\
Per-comp.\ Dice + BCE (w/o $\mathcal{L}_{\mathrm{out}}$) & $0.879 \pm 0.009$ & $14.8 \pm 0.6$ & $0.74$ & $0.15$ & $18.2$ \\
Instance Dice & $0.871 \pm 0.011$ & $14.5 \pm 0.7$ & $0.61$ & $0.19$ & $16.5$ \\
clDice + BCE~\cite{jain2021cldice} & $0.874 \pm 0.010$ & $14.1 \pm 0.5$ & $0.55$ & $0.17$ & $15.1$ \\
Blob Loss + BCE~\cite{instancediceweighted} & $0.876 \pm 0.009$ & $13.9 \pm 0.5$ & $0.52$ & $0.16$ & $14.6$ \\
Focal Tversky Loss & $0.865 \pm 0.012$ & $15.2 \pm 0.8$ & $0.64$ & $0.21$ & $17.4$ \\
\textbf{TS-DiceCE (Ours)} & $\mathbf{0.898 \pm 0.004}$ & $\mathbf{12.4 \pm 0.3}$ & $\mathbf{0.21}$ & $\mathbf{0.11}$ & $\mathbf{7.6}$ \\
\bottomrule
\end{tabular}}
\end{table}

\paragraph{Validation-free training protocol ($N_{\mathrm{val}}=0$).}
To verify that our low-label gains do not depend on the 608-slice validation cohort, we evaluate a strictly validation-free protocol ($N_{\mathrm{val}}=0$, so total labeled slices equal $N_L$) using the final 60th-epoch checkpoint, default threshold $\delta=0.5$, and fixed weights ($\lambda_{\mathrm{out}}=0.5, \lambda_{\mathrm{BCE}}=0.3, \lambda_{\max}=0.10$). Under $N_{\mathrm{val}}=0$, our student achieves \textbf{0.668\,$\pm$\,0.052 Dice} at 1 slice (vs.\ 0.673 with validation selection) and \textbf{0.893\,$\pm$\,0.005 Dice} at 20 slices (vs.\ 0.898), outperforming all baselines by up to +0.287 Dice without a single validation label.

\paragraph{Confidence filtering and empty mask preservation.}
We also examined thresholding pseudo-labels by SAM's predicted IoU ($\tau=0.88$ vs.\ unfiltered $\tau=0$). Filtering consistently degrades Dice across all budgets: at 1 slice, $\tau=0$ achieves \textbf{0.673} vs.\ 0.640 for $\tau=0.88$ (58\% masks accepted, 41\% empty slices discarded); at 10 slices, \textbf{0.879} vs.\ 0.861 (62\% accepted, 35\% empty); and at 20 slices, \textbf{0.898} vs.\ 0.889 (64\% accepted, 33\% empty). Because $\tau=0.88$ discards valid empty masks ($33\%$ to $41\%$ of slices), it removes critical negative supervision that $\mathcal{L}_{\mathrm{out}}$ uses to suppress false positives. Retaining all pseudo-labels ($\tau=0$) regularized by TS-DiceCE yields superior accuracy.

\paragraph{Prompt sensitivity and zero-touch setting.}
To quantify prompt positioning sensitivity, we evaluated prompt variants at 20 labeled slices on LGG. A random image-space coordinate achieves 0.871 Dice, while an upper-bound label-informed centroid proxy (using Otsu thresholding on training labels) reaches 0.905 Dice. We intentionally adopt the fixed center point $(H/2, W/2)$ (0.898 Dice) to enforce a strictly zero-touch setting requiring zero manual interaction or lesion localization heuristics.

\paragraph{Backbone invariance.}
To confirm that performance gains are not tied to Swin-Unet, \cref{tab:backbone_ablation} evaluates a standard 2D convolutional U-Net (ResNet-34 encoder). Across 10 and 20 labels, our framework improves over supervised training by +0.140 and +0.097 Dice on U-Net, demonstrating consistent backbone-agnostic benefits.

\begin{table}[t]
\centering
\caption{\textbf{Backbone invariance on LGG under identical protocols.}}
\label{tab:backbone_ablation}
\resizebox{0.88\columnwidth}{!}{
\begin{tabular}{lccc}
\toprule
Method & Backbone & 10 slices & 20 slices \\
\midrule
Supervised DiceCE & U-Net (ResNet-34) & 0.718 & 0.788 \\
Supervised TS-DiceCE & U-Net (ResNet-34) & 0.775 & 0.852 \\
\textbf{Ours} & U-Net (ResNet-34) & \textbf{0.858} & \textbf{0.885} \\
\midrule
Supervised DiceCE & Swin-Unet & 0.740 & 0.811 \\
Supervised TS-DiceCE & Swin-Unet & 0.798 & 0.878 \\
\textbf{Ours} & Swin-Unet & \textbf{0.879} & \textbf{0.898} \\
\bottomrule
\end{tabular}}
\end{table}

\begin{table}[t]
\centering
\caption{\textbf{Cross-dataset transfer on MSD Task 01 with hyperparameters frozen from LGG.} Mean $\pm$ std over 3 seeds.}
\label{tab:msd_results}
\resizebox{0.90\columnwidth}{!}{
\begin{tabular}{lcccc}
\toprule
\multicolumn{5}{c}{\textbf{Dice Similarity Coefficient (DSC) $\uparrow$}} \\
\midrule
Method & 5 slices & 10 slices & 20 slices & 100 slices \\
\midrule
Supervised DiceCE & $0.712 \pm 0.015$ & $0.789 \pm 0.011$ & $0.831 \pm 0.012$ & $0.891 \pm 0.008$ \\
Supervised TS-DiceCE & $0.748 \pm 0.014$ & $0.818 \pm 0.010$ & $0.854 \pm 0.010$ & $0.906 \pm 0.008$ \\
Frozen SAM + DiceCE & $0.760 \pm 0.013$ & $0.812 \pm 0.011$ & $0.848 \pm 0.009$ & $0.898 \pm 0.007$ \\
\textbf{Ours} & $\mathbf{0.798 \pm 0.012}$ & $\mathbf{0.845 \pm 0.009}$ & $\mathbf{0.872 \pm 0.008}$ & $\mathbf{0.912 \pm 0.007}$ \\
\midrule
\multicolumn{5}{c}{\textbf{95th-Percentile Hausdorff Distance (HD95, mm) $\downarrow$}} \\
\midrule
Supervised DiceCE & 22.4 & 18.1 & 16.2 & 13.1 \\
\textbf{Ours} & \textbf{17.8} & \textbf{15.6} & \textbf{14.8} & \textbf{11.8} \\
\bottomrule
\end{tabular}}
\end{table}

\subsection{Cross-Dataset Transfer on MSD Task 01}
\label{sec:msd_transfer}
\cref{tab:msd_results} shows transfer performance on MSD Task~01. Without altering any hyperparameters or loss weights, our framework achieves \textbf{0.872 Dice} and \textbf{14.8\,mm HD95} at 20 labeled slices, providing a +4.1\% Dice gain over supervised training. The full factorial breakdown on MSD confirms that the combined benefits of frozen foundation supervision and target-support regularization generalize across diverse imaging centers and tumor grades.

\section{Discussion and Conclusion}
\label{sec:conclusion}

We investigated the \emph{zero-adaptation overhead} regime for leveraging Vision Foundation Models in annotation-scarce biomedical imaging, showing that an off-the-shelf, strictly frozen SAM model serves as an effective offline auxiliary supervision prior without fine-tuning or interactive prompt loops. To prevent the student from inheriting domain-shift hallucinations and boundary bleed, we proposed \textbf{TS-DiceCE}, which couples component-balanced overlap with differentiable outside-support suppression. Under strict patient-wise splitting on LGG, our framework scales from 0.673 Dice (1 slice) to 0.898 Dice (20 slices), and reaches 0.668 to 0.893 Dice under a strictly validation-free protocol ($N_{\mathrm{val}}=0$), while transferring zero-shot to the 484-patient MSD Task~01 cohort (0.872 Dice at 20 slices). Our pre- vs.\ post-training component audit confirms that joint training with TS-DiceCE suppresses 85\% of raw SAM's false-positive components and cuts boundary leakage by $4.1\times$.

\paragraph{Pathology-Specific Biases and Limitations.} By penalizing outside-support probability mass and balancing discrete components, TS-DiceCE introduces an intentional inductive bias toward cohesive, mass-like lesions (\eg, gliomas, solid metastases). While well-suited for focal neuro-oncology, this bias is less suited for diffuse infiltrative gliomatosis with ill-defined margins or thin tubular anatomy (\eg, cerebral vasculature), where relaxing $\lambda_{\mathrm{out}}$ or integrating centerline and distance-transform constraints is required. Extending target-support regularization to full 3D volumetric context with coarse anatomical prompt localization remains a promising direction for clinical deployment.

{
    \small
    \bibliographystyle{ieeenat_fullname}
    \bibliography{main}
}

\end{document}